\documentclass[letterpaper]{article} 
\usepackage[preprint]{aaai2027}  % DO NOT CHANGE THIS
\usepackage[hyphens]{url}  % DO NOT CHANGE THIS
\usepackage{graphicx} % DO NOT CHANGE THIS
\usepackage{natbib}  % DO NOT CHANGE THIS AND DO NOT ADD ANY OPTIONS TO IT
\usepackage{caption} % DO NOT CHANGE THIS AND DO NOT ADD ANY OPTIONS TO IT
\usepackage{algorithm}
\usepackage{algorithmic}

\usepackage{newfloat}
\usepackage{listings}
\DeclareCaptionStyle{ruled}{labelfont=normalfont,labelsep=colon,strut=off} % DO NOT CHANGE THIS
\floatstyle{ruled}
\newfloat{listing}{tb}{lst}{}
\floatname{listing}{Listing}

\usepackage{booktabs}

\usepackage{pdfpages}

\title{Fit for Purpose? Multi-Stakeholder Perspectives on Evaluations of Language-Based AI in Policing}
\author{
    Mackenzie Jorgensen\textsuperscript{\rm 1}\equalcontrib,
    Nneoma Ogbonna\textsuperscript{\rm 1}\equalcontrib,
    Miri Zilka\textsuperscript{\rm 2},
    Muffy Calder\textsuperscript{\rm 3},
    Marion Oswald\textsuperscript{\rm 1}
}
\affiliations{
    \textsuperscript{\rm 1}Northumbria University\\
    \textsuperscript{\rm 2}University of Cambridge\\
    \textsuperscript{\rm 3}University of Glasgow\\
    mackenzie.jorgensen@northumbria.ac.uk
}

\begin{document}

\maketitle

\begin{abstract}
Police forces within England and Wales are building and procuring language-based artificial intelligence (AI) systems at pace, aiming for productivity gains. Inaccurate outputs from these AI systems can have negative real-world effects, damaging the model of policing-by-consent. Current automatic speech recognition (ASR) and large language model (LLM) evaluations do not map well to the complex policing domain, with cascading effects across the justice system. Police want to build evaluation frameworks that can provide insights into whether language-based AI systems are ``fit for purpose". We convened a multi-stakeholder 1.5 day workshop in November 2025 with police, government, civil society, and industry representatives to explore the evaluation requirements for two ASR and two LLM policing use cases. Through reflexive thematic analysis, we analysed the data from the workshop. Our findings show that while most of the technical concerns are not unique to policing, the potential implications  present a more complex challenge. Standard metrics are not sufficient and police may not have the resources to  design and run evaluations for these systems on their own. These evaluations are not trivial and we outline a number of requirements, ranging  from the data needed, to  what to measure,  and who  should conduct them. We recommend that if robust evaluations of ASR and LLM systems within policing cannot be conducted, then forces should exercise severe caution before deployment.
\end{abstract}

\section{Introduction}

The adoption of artificial intelligence (AI) in policing is accelerating. Language-based AI systems such as automatic speech recognition (ASR) and large language models (LLMs), are increasingly being integrated into police workflows worldwide, and specifically in the UK~\cite{taka2025mapping}. While these are not the only AI-based technologies used by police, they present unique challenges and can lead to significant negative consequences in this high-stakes context, affecting case progression, evidential integrity, and justice outcomes. This is not just a hypothetical concern but an urgent and current issue with real-world consequences, as evident from a recent incident. In January 2026 the Chief Constable of West Midlands Police (one of the largest forces in the UK) wrote to Parliament~\cite{wmp-email} to clarify that the erroneous intelligence they were presented about Maccabi Tel Aviv -- which contributed to a controversial decision to ban fans from that club from attending a football match -- arose from the use of Microsoft Copilot, an LLM. The Chief Constable subsequently made a decision to retire~\cite{westmidlands-chief-2026}. This incident illustrates a prevalent risk: officers are being encouraged to use AI systems for efficiency gains~\cite{NPCCAICovenant, NPCCAIPlaybook} despite these systems regularly producing outputs that are confidently presented but can be factually wrong~\cite{xiong2024can, yona-etal-2024-large}. 
%Although ``hallucination'' is a common term in the LLM literature, we choose to use non-anthropomorphic language, so use terms like ``errors'' or ``erroneous outputs'' instead.
In theory, officers are supposed to check the AI outputs, but in practice this can be difficult to do and can negate any efficiency gains. 

The susceptibility of LLM and ASR systems to errors demands that if police forces want to utilise these technologies, there should be rigorous testing put in place to test whether and how these may be used within high-stakes operational contexts. However, what that rigorous testing should look like is an open question. Due to the wide variety of errors and failures, standard LLM and ASR benchmarks do not provide reliability in these specialised contexts, and a more domain-specific approach is needed. To help shape these urgently needed evaluations within the policing context, we conducted a 1.5-day multi-stakeholder workshop addressing the research question: \textit{what do different stakeholders believe are the most critical considerations, questions, and recommendations for evaluations of ASR and LLM systems in policing in England and Wales?}

We find that all stakeholders, including voices within policing, had concerns about the rapid incorporation of these systems. Evaluation design is not trivial, and the readiness to run evaluations is poor: police do not have the resources to build and run these evaluations alone. We conclude that more caution from the side of policing is needed, as well as more collaboration with external stakeholders, such as academics, to build evaluations that may enable responsible utilisation of these technologies within policing.  

\section{Background and Related Work}
\label{sec:lit}

In this section, we overview the landscape of AI adoption in UK policing and language-based AI evaluations.

\subsection{Police Adoption of AI}

Sustained financial pressure and increasing amounts of digital data (e.g., CCTV footage, phone records) have intensified pressure on forces to improve productivity~\cite{babuta2020data}. AI systems have emerged as a technology through which forces hope to achieve productivity gains and cost savings~\cite{walley2025evaluation}. 
A recent study of police AI use across England and Wales found 70 systems in different stages of deployment across the justice system: 58\% of them support with analysis, 27\% of them support with synthesis, and 40\% support with generation~\cite{taka2025mapping}, with the majority of the generation systems likely built with language-based AI.  For example, Microsoft Copilot is used by many forces as well as the Crown Prosecution Service, Probation Service, and the Ministry of Justice. Another tool adopted by at least three forces is Bobbi, which is a non-emergency chatbot for public queries~\cite{bobbi}. Forces appear to have an ample appetite to develop or procure, and ultimately adopt, language-based AI to support them in a multitude of tasks -- from administrative to investigative ones. 

The use of AI and data-driven approaches have led to concerns and demonstrable issues, particularly around racial bias~\cite{ensign2018runaway, zilka2023progression}, power imbalance~\cite{ziosi2024evidence, kaufmann2024}, and over-policing of marginalised communities~\cite{lum2016predict,brayne2017big,richardson2019dirty}. Although these studies did not focus specifically on language-based AI systems, these AI systems have been shown to exhibit racial bias~\cite{koenecke-2020,mirza-2025}. It is important to acknowledge these issues are highly relevant to all technological deployments within the justice system. 

Adopting language-based AI systems within policing comes with a host of risks~\cite{calder2026responsible}. For a policing-specific example, an LLM tasked with generating a witness statement might rephrase offensive language from an ASR-generated transcript -- a common failure -- which could harm the evidence’s integrity as it continues through case progression. Take another instance, an ASR could miss a key word in a witness interview, replacing ``I didn't commit the crime'' with ``I did commit the crime''; this one wrong word, a small error from a technical perspective, can make all the difference in an investigation and for case progression. 

\subsection{Responsible AI Frameworks for Policing}

In England and Wales, policing has developed multiple frameworks in recent years, indicating their commitment to the responsible use of AI. One of these frameworks is the Responsible AI Checklist for Policing, which provides a questionnaire for those writing and qualitatively evaluating AI assessments ~\cite{npcc2025raichecklist}. Another framework, from the \citet{NPCCAIPlaybook}, is the Artificial Intelligence Playbook for Policing, which was developed to provide best practice and guidance on  using AI effectively and doing so responsibly. These frameworks aim to strengthen AI governance, and are helpful at outlining risks and recommending practices and proper governance. However, they do not provide technical guidelines on evaluations, and there is a lack of clarity around how evaluations, in particular for language-based AI systems, should be designed and run.  

\subsection{Evaluations of AI in Policing}

Evaluations of AI systems in policing are usually not made publicly available. The National Physical Laboratory’s evaluations of facial recognition technologies from 2023 and 2025 are some the few available evaluations about a live AI system in policing~\cite{nplreport-2023, nplreport-2025}. The \citet{College-of-Policing-Review} publishes limited reports on their evaluations of AI systems, which are not very detailed. In terms of evaluations for language-based AI, to our knowledge, only one study provides an in depth look at their evaluation of Hertfordshire Constabulary’s assessment of Anathem Digital Assistant (ADA) which generated witness statements from domestic abuse video calls~\cite{walley2025evaluation}. ADA produced readable statements with few grammatical errors and supported officers who struggled with writing, but also introduced narrative gaps, erroneous details, and an overly academic tone~\cite{walley2025evaluation,adams2026good}. The evaluation was focused on system performance and productivity, with limited attention to impacts on affected individuals, or downstream consequences for case progression, reflecting the broader pattern of narrow, efficiency-led evaluation.

\subsection{Engaging Stakeholders about AI \& Policing}

Our research fits within a growing body of work that seeks to engage with police and relevant stakeholders about AI technologies and their views on them. A few studies have interviewed police personnel in the UK about live facial recognition technology~\cite{Urquhart04052022}, algorithmic transparency~\cite{zilka2023exploring} and integrating AI and data science into policing workflows~\cite{kearney2024_beyond}. A study from the United States (US) engaged with researchers, community organisations, and public sector stakeholders (with only a couple of police representatives) to learn their views on algorithmic bias and the Chicago crime prediction algorithm~\cite{ziosi2024evidence}. 
Another study from the US considered a single crime-mapping application and collected police, community, and technical stakeholders' views on the application in context; the findings highlighted the importance of bringing multiple and various perspectives in when considering police AI applications~\cite{haque2024we}. 
Recently, in an academic and Police Scotland collaboration, human-AI interfaces were developed and evaluated for supporting missing persons investigations; this collaboration provided insights into applying LLM-based technologies in high-risk contexts~\cite{labedzka-26}. To the best of our knowledge, there has not been multi-stakeholder engagement on views about the police evaluation of ASR and LLM technologies with which we can compare our results, highlighting the novelty of our work.

\subsection{ASR and LLM Benchmarks}

ASR and LLM systems are typically evaluated through automated, human or hybrid methods, underpinned by metrics and benchmarks. Common metrics for the tasks we consider include: Bilingual Evaluation Understudy (BLEU) for translations~\cite{papineni2002bleu}, Word Error Rate (WER) for transcription accuracy~\cite{von2025word}, and Recall-Oriented Understudy for Gisting Evaluation (ROUGE) for  summarisation~\cite{lin2004rouge}. While these metrics capture parts of linguistic performance, they reduce complex outputs to similarity scores that do not fully reflect meaning, intent, or downstream impact~\cite{papineni2002bleu, lin2004rouge, zhang2019bertscore, von2025word}. For example, Word Error Rate can be low, and the meaning of that text could still be significantly altered. For evaluations in policing, that meaning, intent and downstream impact is critical to evaluate. 
Benchmarks typically complement metrics by providing standardised datasets and evaluation tasks against which models are tested~\cite{chang2024-survey}. However, benchmarks are generally not applicable for the policing domain due to data sensitivity and security issues. Given the limited capability of general evaluation approaches to capture the nuance required for policing, we argue that additional, police-specific evaluations are urgently needed.

\section{Methodology}
\label{sec:methods}

\begin{table*}[h] 
   % \small
    %\begin{subtable}{1\linewidth}
        \centering

        \begin{tabular}{l|c|c|c|c|c|c}
        \toprule 
        Org. Type & Industry & Civil Society & Govt. & Police Body & Police Force & Academia \\
        \midrule
        Day 1: 39 attend.    & 4 & 4 & 10 & 5 & 6 & 10 (N. Tech: 5; Tech: 5) \\
        Day 2: 29 attend. & 4  & 3 & 5 & 5 & 4 & 8 (N. Tech : 3, Tech: 5) \\
        \bottomrule
    \end{tabular}
    \caption{The breakdown of our participants by workshop day organised by their organisation type, with the number of daily attendees. Attended from Academia were counted based on their primary expertise: non-tech (N. Tech) included law, linguistics, and policing fields; the tech included computer science and technical adjacent (e.g., AI and data ethics) fields. 
    }
    \label{table:participants-orgs}
\end{table*}

%\subsection{Workshop Approach}
We organised a 1.5-day workshop in collaboration with an AI-focused team from UK policing bodies that was held in London, UK. %[redacted for review]. 
The workshop and subsequent research were approved by the Ethics Committee at Northumbria University. We followed robust and standard participatory and qualitative methods for our research. 
%[redacted for review]. 
For the workshop agenda, see Appendix A. 
On day 1, we began with presentations and a panel of experts on language-based AI and language-based AI use cases within policing, before splitting into five breakout groups discussing what they would require to evaluate for real-world policing use cases. 
Day 2 (a half-day) consisted of five breakout groups where participants continued to discuss evaluation requirements; participants were also given access to working ASR and LLM systems, aligning with the use cases, alongside mock data, to allow for hands-on experimentation. 
Three of the products were from industry, with one developed within a police force in tandem with an industry partner.
 
Breakout groups on both days included people from different backgrounds and disciplines (see Table \ref{table:participants-orgs} for details). This enabled an in-depth exchange between stakeholders who typically operate in different institutional contexts~\cite{zaghloul2022enabling}, which surfaced challenges grounded in real-world operational, legal, and ethical issues. Each breakout group was given a
use case to discuss; two tables reviewed the same use case. The workshop followed ~\citet{chatham-house}: ``participants are free to use the information received, but neither the identity nor the affiliation of the speaker(s), nor that of any other participant, may be revealed''.

On both days, the participants were given information sheets about the use cases (see Appendix B) and on the second day, they were given access to the AI systems. Each use case information sheet includes some insights into the developers' evaluation notes as well; we encouraged participants to not read the evaluation notes until after they had an initial discussion amongst themselves. 
Participants had a couple of hours each day to discuss the evaluation of the system and were given the following prompt: ``Brainstorm what questions/data/evaluations need to be done for robust \& responsible testing of your use case.''; alongside these questions: (1) ``How can you imagine this model making mistakes or causing harm?'' (2) ``What data is needed to evaluate to stress-test the AI?'' (3) ``What (new?) metrics or modes of evaluation should be considered? (LLM judge? Human judges?)'' 
The four policing AI use cases presented and discussed at the workshop were: \\
\textbf{\textit{Use Case 1:}} Translation, an officer reviewing a suspect’s phone download identifies an audio file believed to be relevant to the investigation. Since the audio is not in English, the officer uploads it to the ASR translation system to generate a translated transcript. \\
\textbf{\textit{Use Case 2:}} Transcription, an officer conducts a recorded interview with a vulnerable victim and uploads the audio to an ASR transcription system in order to produce an interview transcript for inclusion in the case file. \\
\textbf{\textit{Use Case 3:}} Video summarisation, an officer attending a public order incident records events using body-worn video and uploads the footage to the LLM summarisation system to generate a concise text summary of what occurred. \\
\textbf{\textit{Use Case 4:}} Text summarisation and information retrieval, an officer takes over an investigation from a colleague and uses an LLM chatbot to quickly understand the key details and context of the case for effective handover. %For more details about this use case, see Figure \ref{fig:ai-box}.

\subsection{Workshop Participants}

We invited over 100 participants from a large collaborative professional network, via email, given their specific expertise. Our goal was to bring together key UK stakeholders in operational policing, technology within policing, responsible AI, forensic transcriptions, ASR and LLM product development, AI assurance, protection of marginalised groups, data protection, and law. We aimed to bring decision-makers in policing together with AI industry leaders and critical voices so that there was a balance and diversity of perspectives. Most participants had some level of prior experience or knowledge with AI. We note that our aim was not to generalise views from the general public but from specific key stakeholders. On the first workshop day, we had 39 attendees join; on the second day, we had 29 attendees join (20 joined for both days). 
The stakeholders who joined from academia were experts in law, linguistics, policing, and computer science and more specifically in the criminal justice system, forensic transcriptions, AI in policing, LLMs, and data and AI ethics. From government, we had representatives from legal bodies, regulators, ministerial departments, and non-ministerial departments. From policing, we had representatives (with community policing and investigations knowledge) from policing bodies as well as attendees from police forces themselves; the attendees from the forces were predominantly innovation and technical staff with expertise across IT governance, data science, cybersecurity, and AI. From industry, we had attendees from AI startups that develop products for domains like policing as well as attendees from startups that assure these high-stakes systems. From civil society, we had participants from law reform charities and organisations supporting marginalised groups, e.g., survivors of sexual violence. We include Table \ref{table:participants-orgs} to show which type of organisation participants were from.
Before the workshop, all participants were given information sheets to review and consent forms to sign. 

\subsection{Data Analysis}

Our analysis included data from five discussion table notes and transcripts from the workshop, 215 pages in total. The transcription of the audio recordings from the table discussions were conducted by paid external transcribers. Two coders (authors of this paper), one with a computer science background and the other with a law background, conducted the reflexive thematic analysis~\cite{braun2021}. 
The coders coded with a conceptual lens in mind so the code labels were on a latent-level. Coding was done via a mixed deductive and inductive approach, where coders were looking for data relevant to ASR and LLM evaluations questions (more deductive) but were open to other interesting insights that arose about AI within policing (more inductive). 20 code labels (see Appendix C) were developed and refined through regular meetings between the coders. After the coders reviewed all notes from both workshop days and the transcripts from workshop day 1, they agreed that they had reached a saturation point of analysis, so they did not code the transcripts from day 2. The hands-on day 2 data reviewed fleshed out similar themes to the first day, and the authors present on both days did not notice a significant shift between the discussions between the days.

\subsection{Positionality}
All but one of the academics who led this study are funded by a project on responsible AI in law enforcement within England and Wales, hence, the focus on policing in this emerging AI space. The authors work in the UK. Some authors have collaborated with police forces before on research and some authors participate in data ethics committees for policing. While we work in parallel and sometimes with the UK's police forces and policing bodies, we maintain our critical academic lens from our respective disciplines: computer science and law. We note that the analysis and writing of this research was done independently from policing contacts and that there are no conflict of interests regarding the outcomes of this research. 

\section{Findings from Thematic Analysis}
\label{sec:findings}

In this section, we describe the three major themes that we found in our analysis: stakeholder concerns, what evaluations should look like, and the potential cascading effects of ASR and LLM adoption. 
We provide quotes to support findings and critical points are italicised. After each quote, we include the corresponding use case and table number. For example, ``(U1, T1)'' denotes a quote about the translation use case discussed at Table 1 (use case numbers correspond to Section \ref{sec:methods}).

\subsection{Stakeholder Concerns}

Many use case discussions centred around concerns, including both overarching concerns which spanned multiple use cases and use case-specific concerns. 

\subsubsection{Technological Capability Concerns}

Across all use case discussions, there were common concerns about what the AI technology can actually achieve. \\ 
\textit{ASR Bias Issues:} A concern ``for gender bias [and] accents'' (U1, T1) was shared regarding the translation use case. When translating and transcribing an audio file, the ASR might perform worse on women's voices than men's voices, highlighting an uneven performance issue that may result in systemic bias. 
Additionally, ASR systems may have significant performance differences for people with less common ``regional accents / dialects'' (U2, T2), common in the UK, leading to similar issues. \\
\textit{LLM Temporality Issues:} LLMs are ``not always the best at...chronologically ordering things,'' (U3, T3) and this could have serious issues when the system's outputs are used for triage or for summarising events. For example, ``if your witness says it was like half one in the morning but actually the CCTV says it was more like half past twelve, chronologically how would it report that...what's its understanding of a timeline?" (U4, T5).\\ 
\textit{LLM Factual Relevance Issues:} Summaries can be useful to understand the factual elements of a given scene, for example, in a video. However, how to ``get the model to focus enough on the factual elements that actually matter'' (U3, T3) is an open question. Participants showed a particular concern if the LLM would include judgments, e.g.,``[X] enter, or is it [X] enters, aggressively'' as pointed out by a government participant (U3, T3).

\subsubsection{Data-related Concerns}

The topic of data arose in all table discussions. Participants expressed that ``you always need to keep hold of the original video,'' audio, or other data to remain accessible, especially ``if there is a contest of legality of the arrest later'' (U1, T1), emphasising the importance of storing \textit{original data as evidence}. This data can come with its own challenges: ``how are we going to deal with a new problem that we have all this video''? (U3, T3). An attendee from the police from a different table shared that that problem is less of an issue: ``\textit{storage is cheap but bringing [data] back and reviewing it is really expensive}'' (U4, T5). The same attendee said that the police have ``shedloads'' of data, but they ``don't know what to do with it'' and the \textit{data quality is ``a bit rubbish}'' (U4, T5). 

\subsubsection{Evaluation Concerns}

There was agreement that proper testing takes ``\textit{a lot of work% to test properly!
}'' (U1, T1); however, it was also highlighted from a policing attendee that testing should be ``\textit{cost-effective and proportionate}'' (U4, T4)---a non-trivial line to determine. Other participants asked more \textit{concrete questions about the evaluation plan and who is evaluating the system}, e.g., ``what triggers a round of evaluation?'' (U4, T4) and ``are we getting the right people evaluating?'' (U4, T5). In addition, a civil society participant expressed concerns about how well the ``human operators understand [the system's] limitations'' (U1, T1) which connects to \textit{a broader concern of ``users' AI competency}'' (U4, T4).

\subsubsection{Use case Specific Concerns}

Participants shared concerns relating to the specific use cases and how the systems' integration within workflows can result in concerns. 
First, we take the ASR translation use case (U1), where an officer identifies an audio file from a suspect's phone deemed as relevant and generates a translated transcription of the file. 
Police sometimes use ASR for a first translation pass of audio to determine which parts of audio might be worth sending to a human translator to officially translate---a form of triage. With that context, a civil society participant was especially interested to know: ``\textit{how often [the ASR system] misses a critical piece of crucial information}'' (U1, T1) because if something critical is missed in the initial ASR generated translation, then the audio sent to the human translator may miss that critical piece and that intelligence could be lost. If the language translated is uncommon, the ``availability of translators'' will be a challenge, resulting in \textit{a slow down of necessary human review due to rare languages}. Lastly, a civil society attendee shared a concern regarding whether \textit{the ASR system ``conveys uncertainty like inaudible}'' (U1, T1) in the translated transcription.

For the ASR transcription use case (U2), participants considered a situation where an officer recorded an interview with a vulnerable victim and the ASR generated the interview transcription afterwards. The vulnerable person may be emotional during the interview. If such uncontrollable factors arise (e.g., ``regional accent, things like emotional state, shouting, whispering, multiple speakers, background noise''), one academic participant submitted that they can ``impact [ASR] performance'' (U2, T2). A reality of using ASR, the academic participant added, is that ``there's \textit{always going to be that kind of variability in [ASR] performance''} (U2, T2).

The video summarisation use case (U3) involved an officer uploading body-worn video footage from a public order incident to an LLM to generate a summary. In the LLM's summary of people at the incident, a participant from government asked: ``will it recognise sex[?]...will it recognise a disabled person[?]'' (U3, T3); these questions relate to complex ethical concerns about \textit{the level of detail to include in summarisations with protected characteristics}. Additionally, another participant from government said that if the LLM system has been procured, then ``you don't really know what the system is doing or how long it's keeping [the video]'' and those are \textit{``fundamental data protection'' concerns that need addressing} (U3, T3). 

The fourth use case, the LLM chatbot (U4), is an information retrieval and summarisation tool that takes in case-related documents and supports officers for case handovers. One of the primary concerns was \textit{how case file size could impact outputs}: there is a concern that longer case files could be ``summarised different[ly] to really short'' case files (U4, T5). Another concern is \textit{AI sycophancy}---that the LLM could ``try to please'' the officer it is assisting (U4, T5). Regarding the types of real cases to begin testing the LLM with, participants agreed that \textit{the system should be tested and ``proven'' first on ``volume crimes'' which are likely less risky, before using it on ``more sensitive datasets}'' (U4, T5). 

We note that these are mostly not policing-specific concerns, and some could be evaluated using standard evaluations. However, participants highlighted these due to the potential high impact and harms they could have on the way justice is carried out, something that is currently very hard to evaluate or estimate. 

\subsection{What Evaluations Should Look Like}

Here, we outline the evaluation requirements that participants shared regarding data, metrics, approaches, and frameworks or environments for safe and robust testing.

\subsubsection{Data Needed for Evaluations and Monitoring}

To begin, participants spoke about how ``comparator human testing'' is needed to compare to the AI's performance (U1, T1). This \textit{data for comparison can serve as a benchmark} that the ASR or LLM system would be evaluated against with the same metrics. Additionally, participants agreed on the importance of having ``\textit{data on outcomes}'' and a civil society attendee added that the data should capture if decisions were actually ``better,'' more ``accurate,'' and more ``fair'' when an ASR or LLM system is used (U3, T3). Paradata was also highlighted: ``the process within which the output is generated, so it records like the human interaction and whatever prompts have been used'' (U3, T3). Paradata collection (e.g., prompts and questions given to the LLM) can be useful for auditing, governance and for human-AI workflow evaluations. Lastly, \textit{data labelling test data within context is critical}; for example, given the video summarisation LLM use case, a participant from industry noted that ``what you really want would basically be a bunch of video[s], ... where someone had gone through and timestamped like particular events of interest'' (U3, T3). This could provide police-related contextual data that could be used when testing the LLM summaries to check if it included what an officer would deem as important.

In these findings we see a clear connection to questions of what is technically achievable, but they are much more tied to the reality and procedures of police investigations. 

\subsubsection{What to measure and how}

Participants shared some metrics (e.g., ROUGE, BLEU, and WER) but focused more on mapping levels of risk to metrics, and on the importance of context and edge cases. 
One participant from industry shared that ``metrics... will depend on how you think [the AI] is going to be deployed, or what your level of risk is'' and this was agreed on by others (U3, T3). This highlights \textit{how critical it is to map potential risks and harms to metrics} within the police context. Measuring efficiency, for example, \textit{assumes} you are achieving the same work at a faster time, an assumption that is often itself not verified. On a different note, participants had varying thoughts about WER. One academic participant said to ``definitely not [use] word error rate which is what most systems are going to use'' (U2, T2). However, the same participant further added that you can use that metric as long as you start with it and ``then dig into the errors...manual analysis'' (U2, T2). The manual analysis can help the evaluator or officer understand if those errors are high risk, e.g., meaning has been changed, or low risk, e.g., grammar differences. While a low WER will indicate a more faithful transcript in terms of words correctly captured, it may not faithfully reflect the preservation of meaning, or of details important for the investigation. Also, participants expressed a need to ``\textit{explore edge cases where [the LLM chatbot] may not have guidance on how to respond},'' including ``grey'' or ``recently changed legal areas'' (U4, T4). 

A popular topic of discussion was how to evaluate the human officer interacting with the ASR or LLM. %The discussions often compared productivity or efficiency and effectiveness. 
As one participant from civil society said, ``\textit{if the outcomes are not good outcomes, productivity doesn't count for very much}'' (U3, T3). Taking the video summarisation use case, an officer could sieve through hours of video by relying on the video summaries; however, those summaries could miss key details or include erroneous, red-herring outputs. Then, while the officer's productivity (e.g., how many videos they can ``review'' in a day) may increase, the quality of the output, and therefore the public service outcomes, may lessen. There was resounding agreement that when checking how the AI fits into the officer's workflow, the police need to ask ``does it benefit the users, in terms of efficiency or effectiveness?'' (U4, T4). Ultimately, integrating these AI into officers' workflows should be ``\textit{less about saving people time and it's more about doing the job better}'' as a participant from government stated (U3, T3).

The \textit{evaluation frameworks mentioned were sandboxes and shadow mode testing}. On the table discussing translation, an attendee from a police body remarked that sandbox environments ``would be a way of testing'' (U1, T1); another civil society attendee on the video summarisation table echoed this sentiment as a civil society participant said that ``sandboxes are really useful'' and ''really insightful'' (U3, T3). These are protected environments in which ASR and LLM systems could be run with non-operational data, so that policing can test and monitor how the systems work without affecting services to the public or policing workflows. Shadow mode testing is a process where AI systems ``runs separately... but then [is] used as a comparator'' (U1, T1) to a current task workflow. However, no specific contextual example was given in the discussion.

\subsection{The Potential Cascading Effects of AI Adoption}
The effects of ASR and LLM integration cascade from the direct impacts on individual officers through to the police workforce, and into the broader justice system. This is one of the places domain knowledge is necessary -- understanding the way data and process flows within the justice system is crucial to evaluating the potential impact of AI adoption.

\subsubsection{Benefits and risks of integrating AI into officers workflows}
Workshop participants discussed many potential impacts of integrating AI into officer workflows; we outline some here. \\
\textit{Potential efficiency gains in processing large-scale data:}
Participants suggested that AI systems may offer potential efficiency gains, particularly in enabling officers to process large volumes of data more quickly. For example, AI systems may assist in “trawling” through, as one participant from government said, “twenty thousand hours” (U3, T3) of video footage that officers would not otherwise have the time or capacity to review. \\
\textit{The risk of priming:}
%One major risk is priming. As one participant explained, officers may struggle to effectively challenge ASR outputs because prior exposure to them shapes their independent judgement. 
Priming was explained by an academic as a cognitive effect in which prior ``exposure to one stimulus subconsciously affects your reaction to another stimulus” (U2, T2). Once an officer has seen an ASR generated transcript, the wording in that transcript may subconsciously guide their interpretation of unclear speech in the audio. After reading the ASR transcript, it can become ``really, really challenging” (U2, T2) for officers to make an independent judgement about what was actually said, because they may begin hearing the audio through the soundscape projected by the ASR output. \\
\textit{The risk of overreliance:}
%Another prominent risk is overreliance, a tendency for officers to place undue trust in AI outputs and rely on them without sufficient independent scrutiny. 
%As one participant put it, officers may “skip actually listening to the audio” where the output  “looks roughly right” (U1, T1). 
Participants suggested that overreliance often arises under conditions of time pressure, where competing demands may discourage careful review: ``If you’re busy and time pressured, maybe you’re not questioning the documents as much as you would have” (U4, T4). 
%Overreliance may stem from ``automation bias,'' a psychological tendency to defer to automated outputs without sufficient critical scrutiny. 
%Practical and institutional pressures compound this risk. Where officers are time-pressured, meaningful oversight may give way to passive acceptance:
Alongside time pressure, participants identified fatigue as a further contributor to overreliance; the practical burden of reviewing lengthy outputs may further reduce active scrutiny. As one participant from academia commented, ``when it comes to if you ask a police officer to review this two-hour long interview transcript, they’re not going to want to listen” (U2, T2). 

%The design of the system itself may also impact officer’s capacity to effectively exercise oversight: \textit{If it becomes overly descriptive or evaluative it may make the officers over rely on and be uncritical of its use} (U3, T3). It is therefore important to design systems in a way that, as a participant from a police force puts it,  “leave[s] the space for the coppers’ intuition” (U3, T3).

\subsubsection{Institutional impact of AI adoption}
The risks of AI adoption extend far beyond the individual officer integrating AI into their workflow.\\ 
\textit{Deskilling and erosion of policing practice:}
Overreliance on AI outputs, and the resulting failure to exercise and sustain experiential knowledge, risks ``deskilling'' officers, with the downstream effect of ``eroding the quality of policing services'' (U4, T5). A further, less visible risk is the erosion of interpersonal dynamics between officers. With the LLM chatbot as an example, there is ``less [officer-to-officer] conversation, ... because [the LLM is] there” (U4, T4). This gradual reduction in officer-to-officer exchange may gradually undermine the collaborative knowledge-sharing that policing relies on, warranting attention. \\
\textit{Interpretive effects of outputs:}
Participants raised concerns about how AI risks can cascade from law enforcement to the courts. %This was exemplified in the transcription use case: for example, where forensic audio or interview is transcribed inaccurately, and tendered in court, it may be ``interpreted in different ways by a jury'' (U2, T2) and that may affect justice outcomes. 
%As stated by one civil society participant: “I’m interested in how the like ums and the ahs and the pauses are transcribed and read (by the jury) because of the ways in which juries can read maybe ‘oh this means that they are either making stuff up or there’s indecision’ when actually it’s quite natural speech patterns” (U2, T2). 
Transcripts carry interpretive weight and linguistic choices in how speech is rendered. An academic gave the example of ``going to” rather than “gonna”, which could be considered ``class or race signifiers,'' shaping how a jury perceives a victim before they even heard them speak (U2, T2). If the written transcript does not reflect how the victim actually presents in oral testimony, jurors may experience a disconnection, feeling the ``victim is somehow less credible'' (U2, T2). \\
\textit{Defence reliance and asymmetries in access:}
%From the defence perspective, LLM-generated summaries of large volumes of video footage may raise questions of completeness and fairness. 
Questions of completeness and fairness may arise from the defense perspective about LLM-generated summaries of large volumes of data. A civil society participant described a scene where the prosecution presents an LLM-generated summary of video, ``if you are the defence you might quite rightly ask well how do we know we're seeing all of the bits that's relevant" (U3, T3); yet, the defence, lacking resources to trawl through the actual data, may have little choice but to rely on that summary, or face drawn-out deliberation. \\
\textit{Evidential implications: }
The evidential implications of ASR and LLM use in policing are significant. 
%One participant stated: “if [AI] is impacting the evidential side, [the police] need to really think about it” (U2, T2). /[unidentified speaker]/
Documentation and process transparency are central to this, as a participant noted, ``once in court, the defence, if they can’t attack the evidence, they’ll attack the process and interrogate the officer about the workings of the system" (U2, T2). 
However, transparency of AI use is not a guarantee of evidential scrutiny, as one civil society participant observed: “sometimes when we talk about transparency [of AI use] in the courtroom you think it’s somehow a guardrail... but actually it doesn’t trigger a sense of fallibility...It increases reliance” (U3, T3).

\section{Discussion}
\label{sec:disc}

While most of the technical concerns (e.g., bias, temporality, and factuality) raised by stakeholders are not unique to policing, we contextualise their potential impacts within the policing domain through our findings. Situating these challenges within the policing domain is important and unlikely to arise in solely technical AI literature, hence a gap our work aims to address. 
Our research highlights the implications, potential consequences, and cascading effects of technical limitations and concerns about ASR and LLM systems, and how they might end up significantly impacting people’s lives and the integrity of the justice system. The value and novelty of our work come from contextualising and adding non-CS perspectives to what is already known from technical literature.

%While most of the technical concerns (e.g., bias, temporality, and factuality) raised by stakeholders are not unique to policing, their potential implications in this context makes adopting these systems in policing a more complex challenge. 

Importantly, even if the technical limitations discussed can be measured by standard metrics (e.g., factual consistency metrics), they are very hard to translate to policing needs: an assessment of whether a use case is “fit for purpose”. \textit{The ``acceptable" level of capabilities will depend on the deployment and the levels of risk, and those calls are not trivial to make}. One naive option is to compare error rates to those of a human, e.g., compare the WER to those of a typist. However, even when this is possible, it is tricky -- WER for which accent? What clarity of audio? Human attention is contextual; they will pay extra careful attention to a part of the conversation that they know is important, where an AI will not. Additionally, technical evaluations are insufficient to evaluate the key human-AI aspects highlighted by participants. For example, one issue raised was the potential overreliance on AI. Measuring meaningful human oversight within human-AI workflows is still an open question~\cite{sterz-2024, collins-2026}, not just within policing. 

This matter of reliance is more nuanced than blind acceptance of AI outputs. One implication from our findings is that \textit{ASR and LLM outputs should not be understood as neutral or objective reproductions} of the audio, text, or video that they draw from. Rather, they are interpretive artefacts~\cite{fraser2022framework} that can prime how officers understand an event, shaping what they treat as salient, influencing investigation and charging decisions, and ultimately affecting how jurors perceive the evidence~\cite{richardson2025understanding}. These cascading effects are the most challenging to measure, evaluate and mitigate and are far beyond current evaluation practices.

These complex evaluation requirements come in striking contrast to what is currently put front and centre in policing evaluations -- time and cost savings. However, this is far from desirable. In fact, \textit{one major point of agreement between stakeholders was that evaluators must decide what an effective integration of language-based AI into workflows looks like for policing}, and that productivity and efficiency mean little if better outcomes and more effective policing practices do not arise. Better assessments, including to determine whether police use of AI is contributing to deskilling, are urgently needed. Realistically, however, policing might struggle to develop better evaluations without support from the AI and AI ethics communities. 

Key questions that stakeholders raised were: who are the evaluators? Who should they be? We argue that evaluations should not completely be done internally within policing; independent testing is recommended, even if that means academics designing the tests and the police running them on operational data. Although there may be challenges around data and access, \textit{developing evaluation pipelines collaboratively with stakeholders from academia, civil society, and marginalised groups will increase the robustness and quality of evaluations}. Although some evaluation collaborations already exist between specific forces and academics, ideally, building robust evaluations would become standard practice for all AI systems in policing. One way to enable this might be through a body that is dedicated to foster this activity. For example, in the UK, there is a new government body, PoliceAI, that launched in 2026 to coordinate the development and assurance of AI systems within policing~\cite{NPCCAICovenant,FromLocaltoNational}. This can potentially form the basis for creating effective mechanisms of engagement with these key stakeholder groups to support a way forward for responsible adoption of AI in policing. 

Although there is pressure for the police to adopt language-based AI, adoption must be done cautiously and with strong care and safeguards~\citep{labedzka-26}. \textit{We stress that for use cases that integrate language-based AI systems into existing workflows, for which robust evaluations cannot be completed, adoption should not be pursued}.
Even the impact from one mistake from an AI system could be monumental in this domain. If these risks come to fruition and happen more often, the public could lose more trust in the police, and the justice system as a whole. 

\subsection{Limitations}

First, although the use case discussions were audio recorded, all table discussions happened in the same room, so the recordings were not of high quality for the human transcribers. However, the transcribers were able to capture the vast majority of the conversations and we are confident the data is reflective of what was said in the workshops. 
In terms of participants in our workshop, we were not able to include significant representation of several marginalised groups (e.g., people of colour, immigrants, queer people, and disabled people). Some organisations that work with those groups took part in the workshop, but we acknowledge those interests and perspectives could have been better represented. 
Our paper does not attempt to ``solve’’ what ASR and LLM evaluations in policing should look like; rather, we aim to open up the evaluation discussion to this high-stakes and high-risk public sector domain and highlight gaps and issues.
We acknowledge that no real evaluations of systems were done in this study and that the findings reflect stakeholders' views and beliefs.

\section{Conclusion}
\label{sec:conc}

This paper provides insight into what key stakeholders believe needs addressing to allow for robust AI evaluations within policing. This includes general issues (e.g., uneven performance), but also risks and issues unique to policing, including the potential cascading impacts of language-based AI on the justice system as a whole. 
Several conclusions follow from our study. First, practitioners should not \textit{assume} that integrating ASR and LLM systems into their workflows will improve their work. Second, where police cannot conduct sufficient technical and human-AI-level evaluations, adoption should be halted. Third, readiness to evaluate is currently poor: police lack the resources to build and run these evaluations on their own. Fourth, the evaluations are not trivial to design—there is, for instance, no accepted standard for evaluating human-AI workflows. Finally, closing these gaps depends on collaboration with independent stakeholders, academia and community representatives foremost among them. Until this evaluation infrastructure exists, the burden of proof should remain on adoption, not on caution.

%\section*{Acknowledgments}

\bibliography{refs}

\clearpage

\newpage

\appendix
\onecolumn

\section{Workshop Agenda}
\label{sec:appendix-agenda}
We include a redacted agenda for the 1.5-day workshop on the following pages. 
\includepdf[pages=-]{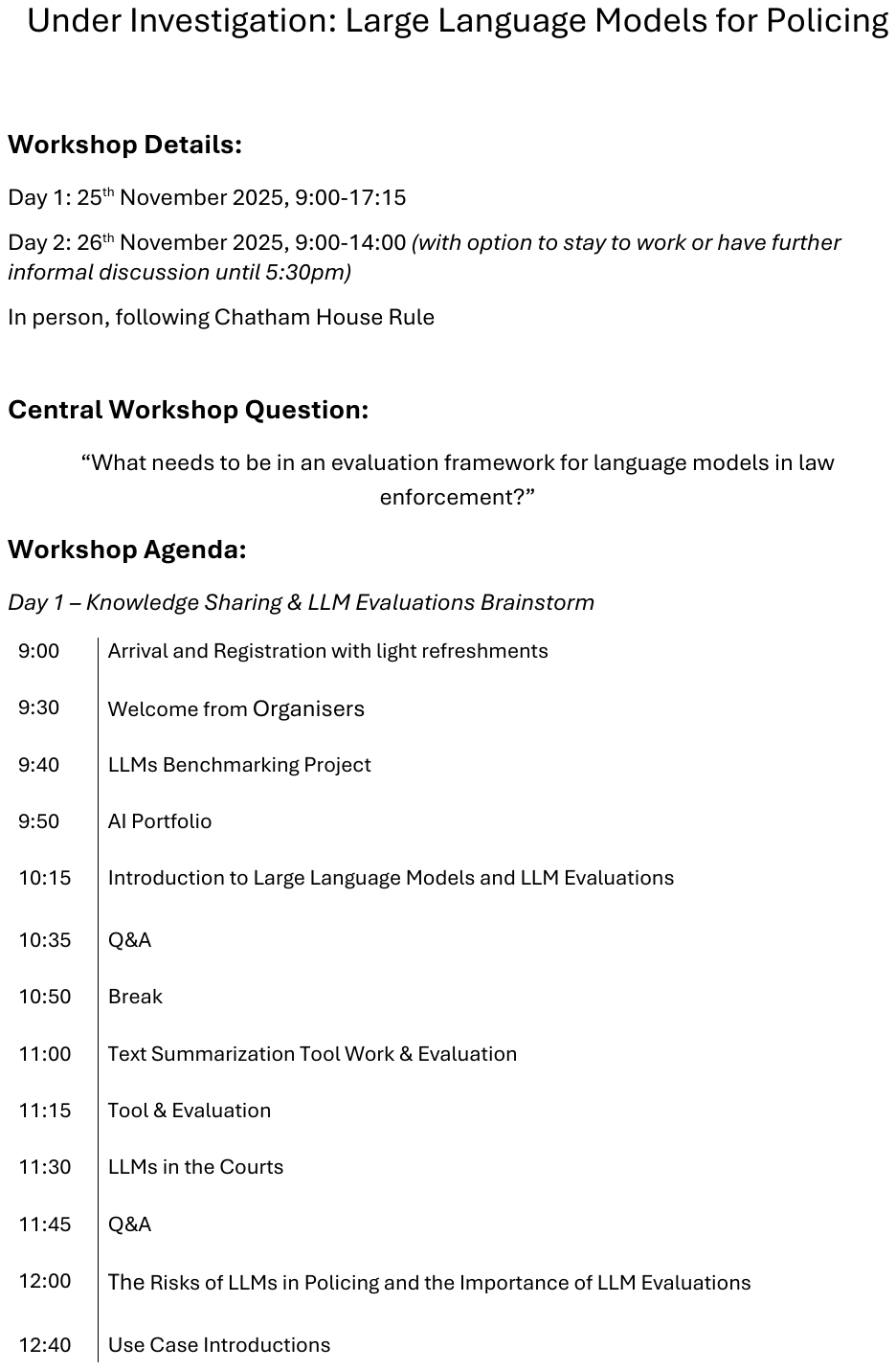}

\section{Use Case Documents from Workshop}
\label{sec:appendix-usecases}
We include redacted versions of use cases 1-3 from the workshop on the following pages, with approval from the developer organisation to share them publicly. We are awaiting confirmation, due to privacy and security concerns, if use case 4, the LLM chatbot (information retrieval and question \& answering) document can be shared publicly. We note that the researchers developed the use case questionnaires and then the developers of the systems filled them in. 

\includepdf[pages=-]{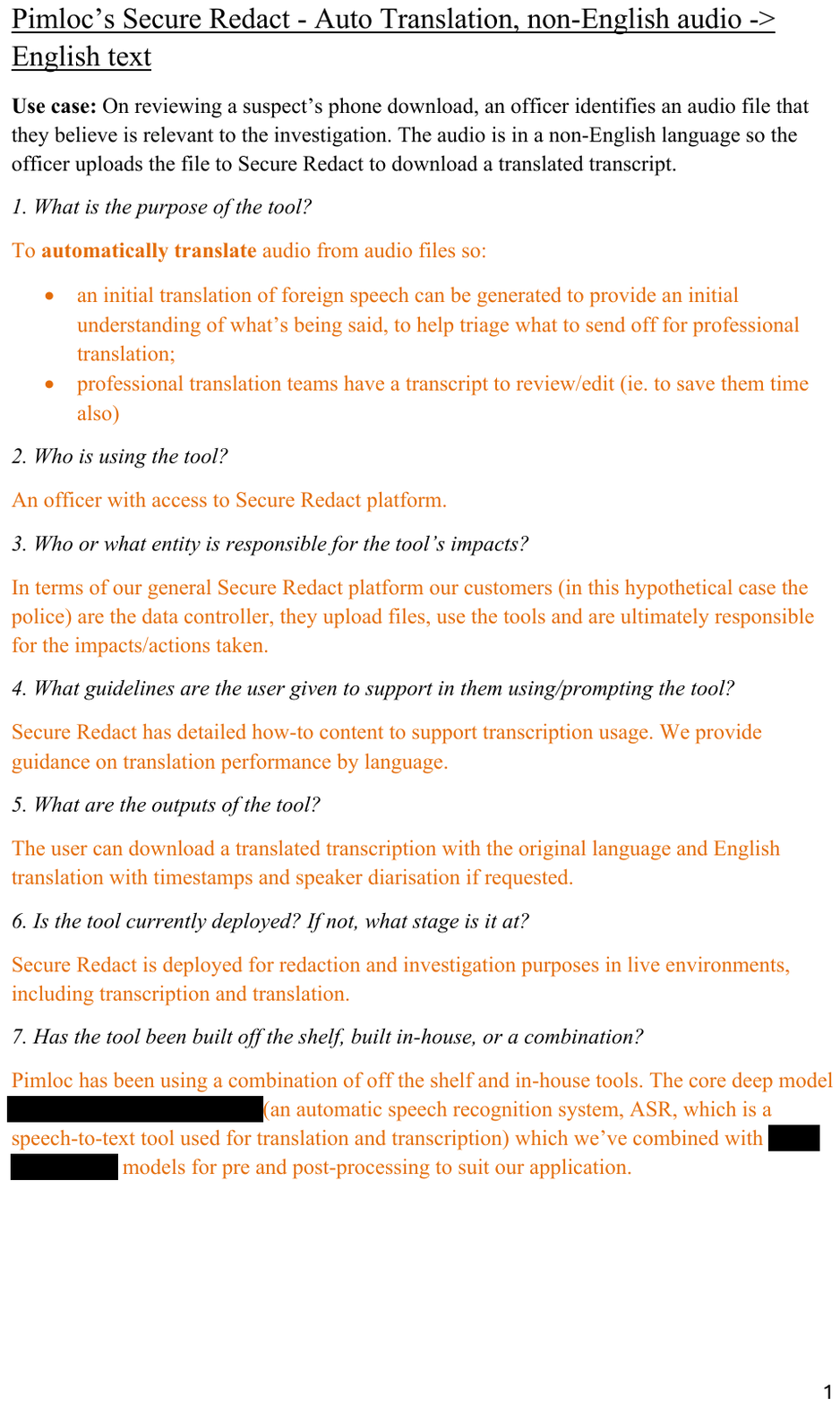}
\includepdf[pages=-]{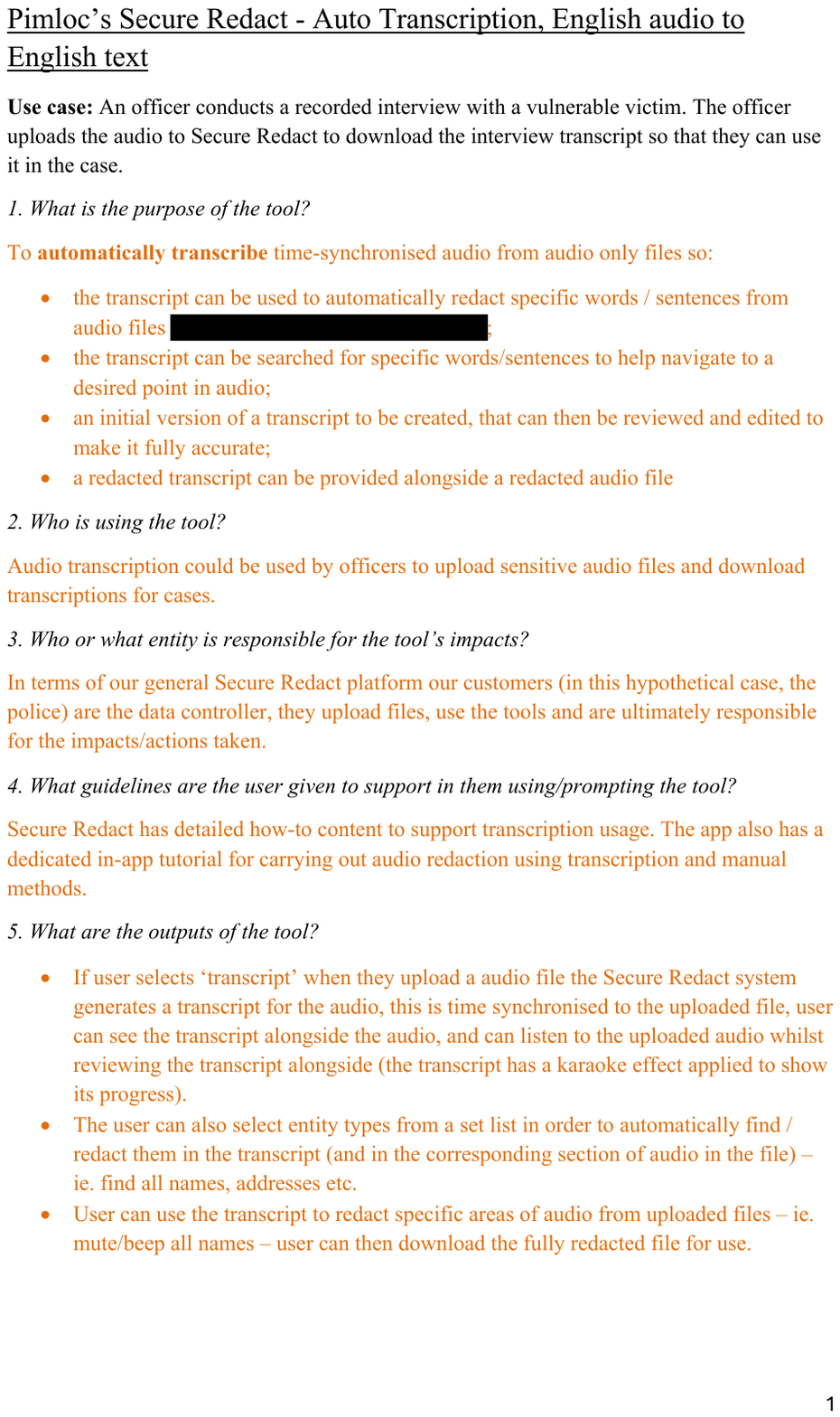}
\includepdf[pages=-]{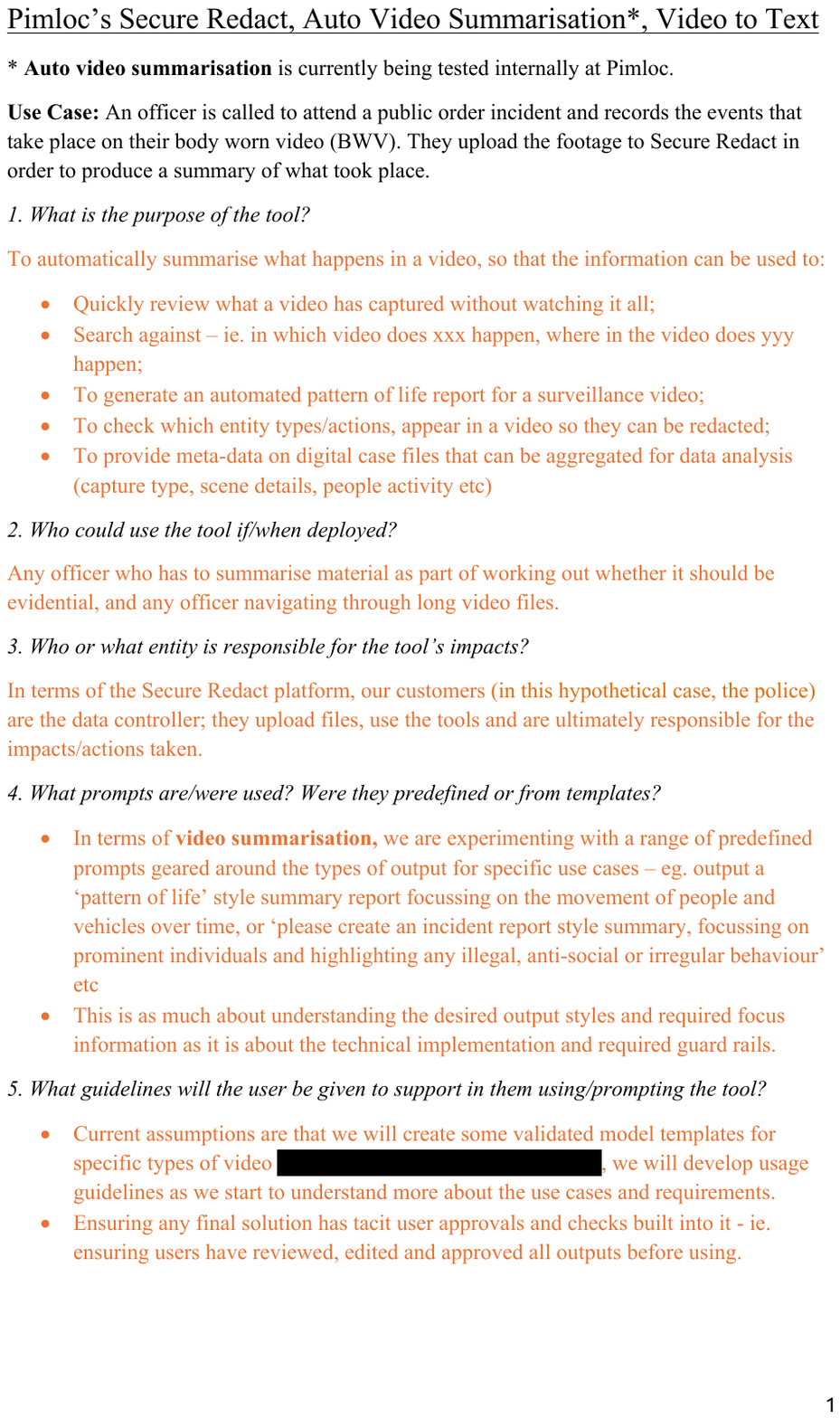}

\section{Details on the Reflexive Thematic Analysis}
\label{sec:appendix-codes}

Here, we include the code labels that the coders developed and used when analysing the transcripts from the workshop. 
\begin{enumerate}
    \item Tech specific concerns (what the tech can do)
    \item Data storage and collection considerations 
    \item Considerations for evaluators
    \item Translation use case challenges
    \item Transcription use case challenges
    \item Video summarisation use case challenges
    \item LLM chatbot use case challenges
    \item Train / test data
    \item Technical / model-level / output evaluations 
    \item Workflow / process / outcome evaluations
    \item Types of evaluation frameworks
    \item The efficiency benefit of LLM adoption
    \item The dangers of priming and overreliance
    \item The trickling effect of AI adoption on the police workforce
    \item Evidential considerations and the justice system impact
    \item Drawing the line on different AI use cases
    \item Best practices for AI adoption
    \item The AI governance safeguards needed for integrating AI into officers’ workflows
    \item Challenges of AI Adoption
    \item AI design improvements / requirements to mitigate challenges
\end{enumerate}

\end{document}